\documentclass{midl} 
\usepackage{graphicx} 
\usepackage{geometry}
\usepackage{blindtext}
\usepackage{amsmath}
\usepackage{amsfonts}
\usepackage{amssymb}
\usepackage{tokcycle}
\usepackage{xcolor}
\usepackage{wrapfig}
\usepackage{pifont}
\usepackage{bbm}
\usepackage{xifthen}
\usepackage{multirow}
\usepackage{hyperref}
\usepackage{algorithm2e}
\usepackage{tikz}
\usepackage{pgfplots}
\usepackage{scalerel}
\usetikzlibrary{positioning, decorations.pathreplacing,calligraphy, calc, shapes.geometric, intersections, arrows}
\usepgfplotslibrary{fillbetween}
\pgfplotsset{compat=1.18}

\title[Biological Spatial Progression in Alzheimer's Disease]{Linking Biological Spatial Progression to Time to Dementia in Alzheimer’s Disease}

\midlauthor{\Name{David Calhas\nametag{$^{1}$}} \Email{david.calhas@fri.uni-lj.si}\\
\Name{Sara Calhas\nametag{$^{2}$}}\\
\Name{Petroula Proitsi\nametag{$^{2,3}$}}\\
\Name{Aleksander Sadikov\nametag{$^{1}$}}\\
\addr $^{1}$ Faculty of Computer and Information Science, University of Ljubljana, Ljubljana, Slovenia \AND
\addr $^{2}$ Centre for Preventive Neurology, Wolfson Institute of Population Health, Queen Mary University of London, London, UK  \AND
\addr $^{3}$ Maurice Wohl Clinical Neuroscience Institute, Institute of Psychiatry Psychology and Neuroscience, King’s College London, London, UK \AND
for the Alzheimer's Disease Neuroimaging Initiative
\footnote{Data used in preparation of this article were obtained from the Alzheimer's Disease Neuroimaging Initiative (ADNI) database (adni.loni.usc.edu). As such, the investigators within the ADNI contributed to the design and implementation of ADNI and/or provided data but did not participate in analysis or writing of this report. A complete listing of ADNI investigators can be found at: \url{https://adni.loni.usc.edu/wp-content/uploads/how_to_apply/ADNI_Acknowledgement_List.pdf}}
}

\newcommand{\amyloid}{A$\beta$}
\newcommand{\tauprotein}{Tau}

\begin{document}

\maketitle

\begin{abstract}
Amyloid (\amyloid{}) and misfolded tau (\tauprotein{}) proteins spread through the brain’s anatomical connections and drive the atrophy and clinical decline of Alzheimer’s disease. Recently developed network models reproduce this spreading, but do not predict when a patient will progress to dementia. We jointly model regional \amyloid{} and \tauprotein{} dynamics, MRI-derived brain atrophy, and time to dementia using a graph-based ordinary differential equation framework initialised from baseline PET measurements. The model matches regional Cox baselines in ADNI and transfers to NACC without refitting, and its hazard recovers a Braak-like \tauprotein{} and default-mode \amyloid{} topography. The anatomical graph is marginally better than random edge swaps, and patient-specific rates are equivalent to the population model. Overall, these results suggest that the risk of dementia is already encoded in the spatial pattern of pathology at the first scan, and that simulating its biology makes this risk interpretable,  specifically identifying regional trajectories and risk maps, at no cost in predictive accuracy. Code is available at \href{https://github.com/DCalhas/survival_graph_diffusion}{https://github.com/DCalhas/survival\_graph\_diffusion}.
\end{abstract}


\section{Introduction}\label{section:intro}

Alzheimer’s disease (AD) is driven by two misfolded proteins, amyloid-$\beta$ (\amyloid{}) and tau (\tauprotein{}), which subsequently contribute to neurodegeneration. Extracellular amyloid-$\beta$ (\amyloid{}) plaques accumulate diffusely across the neocortex, earliest in default-mode regions \cite{palmqvist2017earliest}. Intracellular neurofibrillary tangles of hyperphosphorylated (tau protein (\tauprotein{})) appear in the entorhinal cortex and spread prion-like along axonal connections in the stereotyped Braak sequence \cite{braak1991neuropathological,raj2012network}. We know \tauprotein{} propagation is accelerated by cortical \amyloid{} \cite{therriault2024}. There comes a point where tangle bearing neurons lose synapses and die, producing the regional cortical atrophy that follows the \tauprotein{} topography and drives the staged clinical decline from normal cognition to dementia. Cognitive symptom progression is assessed via the clinical dementia rating (CDR) tests and time to dementia ($\text{CDR}\geq 1$) can be computed for each patient. The main problem of AD progression is that it is noisy and heterogeneous, with high variance between patients with similar pathology \cite{dujardin2020tau,ossenkoppele2021accuracy}. To tackle this problem, we hypothesize progression should be modeled through biology (\amyloid{}, \tauprotein{}, and brain atrophy) along with clinical progression (through time to $CDR\geq 1$), see Sec.~\ref{equation:hazard}.

\begin{figure}[ht]
    \centering
    \input{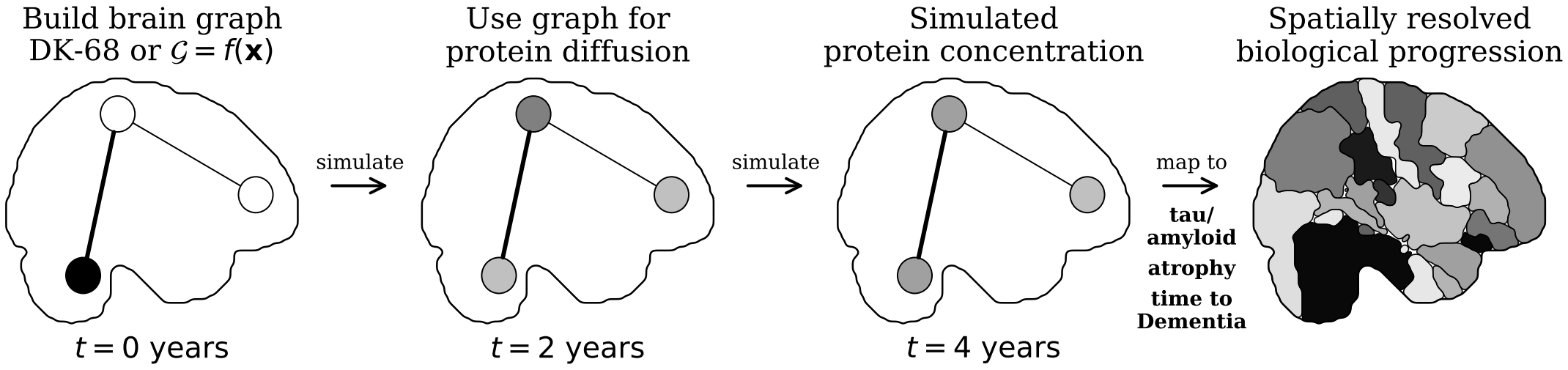}
    \caption{From one landmark \tauprotein{} PET at $t=0$ years, the model simulates regional protein spread and atrophy on a brain graph and reads the simulated state with a jointly learned hazard of time to dementia.}
    \label{fig:abstract}
\end{figure}

The \tauprotein{} protein propagates trans-synaptically along anatomical pathways \cite{raj2012network}. This macroscopic dynamics can be expressed as reaction--diffusion on a brain graph (as illustrated in Fig.~\ref{fig:abstract}), using the graph Laplacian which carries pathology between connected regions while a logistic term captures templated local aggregation with saturation (see Eq. \ref{equation:tau}). This formulation reproduces Braak-like spreading from entorhinal seeds and fits longitudinal \tauprotein{} PET \cite{fornari2019prion,schafer2020network,caon2026high}. By simulating these equations forward (see Eqs. \ref{equation:tau}, \ref{equation:volume_decay}, \ref{equation:hazard}), we can: 1) extract regional trajectories of \tauprotein{}, \amyloid{} and atrophy at any horizon from a single scan; 2) assess mechanistic parameters (growth, spread, coupling) with biological meaning; and 3) estimate a hazard function from the simulated biological states, using the graph eigebasis to derive regional risk maps (see Fig.~\ref{fig:explainability_graph}).

The contributions of this study are:
\begin{itemize}
    \item We propose a coupling mechanism of regional \amyloid{} growth, \tauprotein{} spread and atrophy (see Sec. \ref{section:methods}) on an anatomical graph with an interval-censored hazard of time to dementia (see Eq. \ref{equation:soden}), learned jointly end-to-end through an ordinary differential equation (ODE) solver;
    \item Our model matches regional Cox in discrimination and calibration (see Tab.~\ref{tab:all}), its joint training neither helps nor hurts forecasting, and it adds an interpretable read-out that recovers distributions like a per region Braak \tauprotein{} and default-mode \amyloid{} topography (see Fig.~\ref{fig:explainability_initializations});
    \item We compared the anatomical graph of 68 cortical regions (DK-68) against 100 randomly rewired graphs that preserve each region's number of connections. Anatomical graph produced a marginally lower Tau forecasting error ($0.16\%$, $p=0.010$, see Sec.~\ref{section:results}). We found no statistical significance that patient-specific rates or graphs learned from clinical features, image-encoder embeddings or plasma biomarkers improve forecasts. These results suggest that baseline pathological burden and its spatial distribution may be more informative for predicting disease progression than individualised progression rates within the current modlling framework (see Sec.~\ref{section:discussion}).
\end{itemize}

\section{Related work}\label{section:related}

\noindent\textbf{Network models of \tauprotein{} spread.} Network models simulate \tauprotein{} spread on a fixed connectome: Laplacian diffusion, whose eigenmodes recover dementia-specific atrophy patterns \cite{raj2012network}, and Fisher-Kolmogorov reaction-diffusion \cite{fornari2019prion}, personalised by fitting production and diffusion rates to longitudinal \tauprotein{} PET \cite{schafer2020network}. Functional connectivity predicts where \tauprotein{} accumulates \cite{franzmeier2020functional} and seeding aggressiveness varies between patients \cite{dujardin2020tau}, motivating patient-specific dynamics. Physics-informed deep models learn the propagation: a Fisher-KPP-regularised graph network on individual connectomes \cite{song2020physics}, optimal-mass-transport flows on the cortical mesh \cite{huang2024uncovering}, and diffusion-bridge transport of regional \tauprotein{} between cohort distributions \cite{guo2026dbps}.

\noindent\textbf{Digital twins for Alzheimer's disease.} Mechanistic models fitted to individual ADNI trajectories reproduce the amyloid--tau--atrophy cascade \citep{petrella2024personalized,zheng2022datadriven}, regional \tauprotein{} spread \citep{chaggar2026dynamical} and spatiotemporal biomarker dynamics \citep{wang2026learning}; others simulate or optimise anti-amyloid treatment \citep{lee2026optimal,xu2026neural,geerts2023combined}. Closest to us, \cite{caon2026high,antonietti2026stability} simulate A$\beta$ and \tauprotein{} on brain geometries. We additionally couple amyloid, \tauprotein{} and atrophy to the hazard of the next clinical stage, predicting a new patient's trajectories and time to dementia from a single landmark PET with external ADNI$\to$NACC transfer.

\noindent\textbf{Physics simulations and time-to-event models.} Neural operators serve as fast surrogates of connectome transport models \cite{barron2026tau}, \citet{aslay2026tau} model each region's first passage to \tauprotein{} abnormality, and \citet{hrusanov2025physics} forecast cognitive scores with interpretable latent dynamics. No study couples the regional dynamics to the time to dementia, which ours learns jointly from a single landmark scan.

\section{Background}\label{section:survivalode}

Consider a problem where the likelihood of survival analysis is represented in terms of the hazard function as
\begin{equation}\label{equation:likelihood}
    p(t) = \left(h(t) \exp(-H(t)) \right)^{\delta} \exp(-H(t))^{1-\delta},
\end{equation}
where $h(t)$ is the hazard function, $H(t)=\int_0^t h(\tau)d\tau$, $H(0)=0$ by definition, and $\delta$ denotes the event indicator and is 1 when the event happened. As shown by \citet{tang2022soden}, we can describe the problem as
\begin{align}\label{equation:soden}
    &\text{min} &&  \mathcal{L}_{\text{Surv}} = - \delta \log(h(t)) + H(t) \\
    &\text{s.t.}&&    \log(h(t)) = f_\theta(\mathbf{x}(t))
\end{align}
based on a set of features $\mathbf{x}$. Since a change of clinical stage is only observed between two visits $t_l<t_r$, we use the interval-censored form of this objective, $\mathcal{L}_{\text{Surv\_Interval}} = -\delta\log\left(\exp(-H(t_l)) - \exp(-H(t_r))\right) + (1-\delta)H(t_l)$.

\section{Methods}\label{section:methods}

Our goal is to formulate a system that couples the hazard of time to the next clinical stage with \amyloid{} growth, \tauprotein{} growth and brain atrophy. All states are regional ($R=68$ Desikan--Killiany (DK) parcels), set at $t=0$ from the landmark scans and simulated forward jointly with the cumulative hazard.

\subsection{Protein growth and diffusion}\label{section:amyloid}\label{section:taudiffusion}\label{section:taugraph}

\amyloid{} is defined by $\mathbf{a} = \max(\text{SUVR} - r_a, 0) \in\mathbb{R}^R$ per region, and follows classic logistic growth, $\frac{\text{d}\mathbf{a}}{\text{d}t} = \rho_a\, \mathbf{a} \odot ( 1- \mathbf{a}/K_a)$ with growth rate $\rho_a$ and carrying capacity $K_a$. \amyloid{} evolves autonomously (no input from \tauprotein{}, atrophy or the hazard) but accelerates \tauprotein{} growth and enters the hazard (Section~\ref{section:survivalproteins}). Let $L = D - W = Q \cdot \Sigma \cdot Q^{\top}$ be the Laplacian of an anatomical graph on the parcellation, where $W_{ij}$ is the shared-border length between DK regions, scaled to mean degree 1, and $D$ the degree matrix. With \tauprotein{} $\mathbf{c} = \max(\text{SUVR} - r_c, 0)$, \tauprotein{} spreads as
\begin{equation}\label{equation:tau}
    \frac{\text{d} \mathbf{c}}{\text{d}t}= - \kappa L \cdot \mathbf{c}(t) + \rho_c \left(1+g_a \mathbf{a}(t)\right) \odot \mathbf{c} \odot \left( 1 - \frac{\mathbf{c}}{K_c}\right) + \beta\, \mathbf{c}\odot (\exp(\mathbf{u}(t)) - 1),
\end{equation}
i.e.\ diffusion along the graph, logistic growth accelerated by \amyloid{}, and slowing of \tauprotein{} where tissue has been lost. The offsets $r_a, r_c$ are the 5th percentiles of the landmark regional SUVR on the training fold (per tracer family), keeping both protein states non-negative.

\subsection{Brain volume decay}\label{section:atrophy}

Brain volume evolves towards a \tauprotein{}-dependent equilibrium size,
\begin{equation}\label{equation:volume_decay}
    \frac{\text{d} \mathbf{u}}{\text{d}t} = \frac{3}{\hat{\tau}} \left( 1 - \frac{\exp(\frac{\mathbf{u}}{3})}{\boldsymbol{\alpha}(\tilde{\mathbf{c}})}\right), \qquad \boldsymbol{\alpha}(\tilde{\mathbf{c}}) = 1 - \gamma\, \frac{\left(\tilde{\mathbf{c}} - c_{\text{cr}}\right)_{+}}{1 - c_{\text{cr}}},
\end{equation}
where $\mathbf{u} = \log(V/V_0)$ is the log volume ratio relative to the landmark MRI ($\mathbf{u}(0)=\mathbf{0}$), $\tilde{\mathbf{c}} = \mathbf{c}/K_c$, the learned scalars are the time scale $\hat{\tau}$, maximum volume loss $\gamma \in (0,1)$ and threshold $c_{\text{cr}} \in (0,1)$, $(\cdot)_+$ is softplus-smoothed and $\boldsymbol{\alpha}$ clamped at $0.05$. This is the regional form of the tissue-growth model of \cite{antonietti2026stability}, 
where each region relaxes with rate $3/\hat{\tau}$ towards linear size $\boldsymbol{\alpha}$ (volume $\boldsymbol{\alpha}^3$), so regions with more \tauprotein{} shrink further, and regional differences in atrophy rate arise only through $\tilde{\mathbf{c}}$.

\subsection{Survival analysis on the simulated state}\label{section:survivalproteins}

The hazard reads the simulated regional state in the eigenbasis of the graph,
\begin{equation}\label{equation:hazard}
    \log(h(t)) = \eta_0 + \gamma_0 t + \mathbf{s}_c^\top \cdot Q^\top \cdot \frac{\mathbf{c}(t)}{\sigma_c} + \mathbf{s}_a^\top \cdot Q^\top \cdot \frac{\mathbf{a}(t)}{\sigma_a} + \mathbf{s}_u^\top \cdot Q^\top \cdot \frac{\mathbf{u}(t)}{\sigma_u},
\end{equation}
where $\sigma_m$ is the training-set standard deviation of each modality (one scalar each) and $\gamma_0$ the log-hazard drift (Gompertz baseline) \cite{gompertz1825,klein2003survival}: $\mathbf{s}_m$ weights each eigenmode and $Q\cdot\mathbf{s}_m$ is the corresponding regional influence map, showing which regions matter most for the hazard to the next stage. The hazard has no other input, risk at $t=0$ is read from the landmark PET state itself ($\mathbf{u}(0)=\mathbf{0}$), and $\mathbf{s}$ carries an L1 penalty, so all parameters are learned end-to-end through the solver.

\subsection{Patient-specific rates and graphs}\label{section:tauimage}

In the main model (PET-ODE) the rates are shared by all participants. In the variants, a linear head maps a pre-landmark vector $\mathbf{e}_i$ (clinical features; BrainIAC or MedSigLIP embeddings of the landmark \tauprotein{} PET, reduced to 32 PCs; or plasma: log pTau217, A$\beta_{42/40}$, log NfL, log GFAP) to the coefficients of the $k=10$ smoothest eigenmodes, $\mathbf{m}_{c,i} = Q_{:k} \cdot A_c \cdot \mathbf{e}_i$ (likewise $\mathbf{m}_{u,i}$ with $A_u$), scaling the population rates as $\rho_c e^{\mathbf{m}_{c,i}}$ and $\frac{3}{\hat{\tau}} e^{\mathbf{m}_{u,i}}$; $A_c, A_u \in \mathbb{R}^{k\times F}$ start at zero and are ridge-penalised, so a missing $\mathbf{e}_i$ (set to $\mathbf{0}$) yields exactly the population rates. The learned-graph variants condition the diffusion operator through either the eigenvalues only, $L_i = Q\cdot \text{diag}(\boldsymbol{\lambda}^0 \odot e^{G \cdot \mathbf{e}_i + \mathbf{g}})\cdot Q^{\top}$ (anatomical eigenbasis kept), or the full edge set, $\log W_i = G \cdot \mathbf{e}_i + \mathbf{g}$ on the $\binom{R}{2}$ upper-triangle entries, with $L_i = D_i - W_i$ and a differentiable eigendecomposition whose backward pass is stabilised by Lorentzian broadening of the eigenvalue gaps.

\subsection{Learning objective}

The complete loss sums forecasting and time to dementia, $\mathcal{L}= \mathcal{L}_{\text{Sim}} + \mathcal{L}_{\text{Surv\_Interval}}$. Forecasting is Gaussian with a learned standard deviation per modality, $s_m=\log(\sigma_m^2)$,
\begin{equation}\label{equation:forecast_loss}
    \mathcal{L}_{\text{Sim}} = \sum_{m \in \{c,a,u\}} \frac{1}{|\mathcal{O}_m|}\sum_{(t,r) \in \mathcal{O}_m} \left( \frac{(y_{m,r}(t) - \hat{y}_{m,r}(t))^2}{\exp(s_m)} + s_m \right),
\end{equation}
where $\mathcal{O}_m$ are the region--time pairs of a participant with a follow-up scan of modality $m$ (participants without one contribute zero), averaged per participant; $\mathcal{L}_{\text{Surv\_Interval}} = -\delta \log\left(\exp(-H(t_l)) - \exp(-H(t_r))\right) + (1-\delta) H(t_l)$ is the interval-censored survival loss of Eq. \ref{equation:soden}.

\section{Experimental setting}\label{section:setting}

\noindent\textbf{Datasets.} We use ADNI\footnote{Data used in the preparation of this article were obtained from the Alzheimer’s Disease Neuroimaging Initiative (ADNI) database (adni.loni.usc.edu). The ADNI was launched in 2003 as a public-private partnership, led by Principal Investigator Michael W. Weiner, MD. The primary goal of ADNI has been to test whether serial magnetic resonance imaging (MRI), positron emission tomography (PET), other biological markers, and clinical and neuropsychological assessment can be combined to measure the progression of mild cognitive impairment (MCI) and early Alzheimer’s disease (AD).} and NACC (with SCAN imaging).\footnote{Regional \tauprotein{} and \amyloid{} SUVR over the 68 Desikan--Killiany regions and FreeSurfer volumes come from the processed tables of ADNI (UC Berkeley pipeline) and of NACC, derived from the Standardized Centralized Alzheimer’s and Related Dementias Neuroimaging (SCAN) initiative and the Consortium for Clarity in ADRD Research Through Imaging (CLARiTI), NACC volumes relative to each participant’s landmark MRI, \amyloid{} Centiloid-anchored across tracers; these states enter the model as described in Section~\ref{section:amyloid}, and the observed annual change per region by progression group is shown in Appendix~\ref{app:observed_change} (Fig.~\ref{fig:dataset_adni_truth}).} The landmark is each participant's first quality-controlled \tauprotein{} PET at $\text{CDR}=0$ or $0.5$. The outcome is the time to the first confirmed $\text{CDR}\geq1$, interval-censored between consecutive visits. All analyses use the full landmark cohorts: 673 ADNI participants (388/285 at $\text{CDR}=0$/$0.5$; median observed time 4.1 years; 444 with PET follow-up, used for the forecasting error; 41 conversions from $\text{CDR}=0.5$) and 721 NACC participants (412/309; 1.8 years; 138 with follow-up; 36 conversions). 
Regional \tauprotein{} and \amyloid{} SUVR over the DK-68 regions and FreeSurfer volumes come from the processed tables of ADNI (UC Berkeley pipeline) and NACC/SCAN, NACC volumes relative to each participant's landmark MRI, \amyloid{} Centiloid-anchored across tracers. These states enter the model as described in Section~\ref{section:amyloid}, and the observed annual change per region by progression group is shown in Appendix~\ref{app:observed_change} (Fig.~\ref{fig:dataset_adni_truth}).

\noindent\textbf{Simulation and training (torchdiffeq).} The system (with cumulative hazard appended Eq. \ref{equation:hazard}) is solved with fixed-step RK4 (torchdiffeq; $\Delta t = 0.05$ years) and trained by backpropagation through the solver. We use a 5-fold cross-validation over 5 seeds on ADNI (25 fits; stratified by event and landmark stage), Adam (learning rate $10^{-2}$), full batch, and 400 epochs. For NACC, a single all-ADNI model is evaluated once, with a 1000-resample participant bootstrap for uncertainty. The pre-landmark features $\mathbf{e}$ of the variant arms (Section~\ref{section:tauimage}) are age, sex, APOE~$\varepsilon4$ count, meta-temporal \tauprotein{} SUVR, Centiloid, hippocampal and ventricular volume and, where stated, the CDR items (median-imputed with missing indicators, standardised on the training fold). The clinical Cox baseline uses the landmark CDR box scores, age, sex and stage.

\noindent\textbf{Diffusion through graph test.} We refit the model on $N=100$ degree-preserving null graphs (within-hemisphere double-edge swaps; each edge keeps its weight, homotopic edges and connectivity preserved) and compare the real graph with a one-sided rank test, $p = (1 + \#\{\text{null} \leq \text{real}\})/(N+1)$, on \tauprotein{} forecast error (primary), alongside a no-diffusion refit ($\kappa \approx 0$). Paired comparisons over the 25 folds use the Nadeau Bengio corrected $t$-test \cite{nadeau2003inference} and are Holm corrected.

\section{Results}\label{section:results}

\begin{table}[ht]
\centering
\caption{Time to dementia (confirmed CDR $\geq 1$) from the landmark \tauprotein{} PET. ADNI: stratified 5-fold CV $\times$ 5 seeds; NACC: trained on all ADNI. Each Cox baseline uses only the named input (clinical = CDR box scores); the PET-ODE uses PET and MRI, Eq.~\ref{equation:hazard}.}
\label{tab:all}
\setlength{\tabcolsep}{4pt}
\begin{tabular}{lcc|cc}
\hline
\hline
 & \multicolumn{2}{c|}{ADNI (CV)} & \multicolumn{2}{c}{NACC (trained on ADNI)} \\
Model & C-Index $\uparrow$ & IBS $\downarrow$ & C-Index $\uparrow$ & IBS $\downarrow$ \\
\hline
Cox, clinical & $\mathbf{0.899 \pm 0.007}$ & $\mathbf{0.0322 \pm 0.0005}$ & $\mathbf{0.956 \pm 0.018}$ & $\mathbf{0.0308 \pm 0.0128}$ \\
Cox, scalar PET & 0.887 $\pm$ 0.004 & 0.0339 $\pm$ 0.0002 & 0.713 $\pm$ 0.120 & 0.0443 $\pm$ 0.0140 \\
Cox, regional PET & 0.893 $\pm$ 0.015 & 0.0359 $\pm$ 0.0025 & 0.773 $\pm$ 0.097 & 0.0437 $\pm$ 0.0137 \\
\hline
PET-ODE & 0.890 $\pm$ 0.005 & 0.0356 $\pm$ 0.0001 & 0.755 $\pm$ 0.104 & 0.0451 $\pm$ 0.0140 \\
\hline
\hline
\end{tabular}
\end{table}

\noindent\textbf{Time to dementia against known baselines.} The PET-ODE discriminated and calibrated like the Cox model on the same regional PET (Table~\ref{tab:all}; at landmark CDR 0.5: ADNI $\Delta C = -0.004$, no evidence of a difference; NACC $\Delta C = -0.009$, 95\% CI $-0.045$ to $0.031$), the clinical Cox was highest in both cohorts, Cox models fitted on the ODE-simulated state at 2 or 4 years were no better than Cox on the landmark PET (ADNI $\Delta C$ $-0.003$ to $-0.012$; NACC $+0.007$, 95\% CI $-0.006$ to $0.021$), and no patient-specific variant changed discrimination or calibration ($|\Delta C| \leq 0.002$).

\noindent\textbf{Forecasting regional \tauprotein{}, \amyloid{} and atrophy.} In ADNI the PET-ODE's \tauprotein{} MAE (0.0563) was slightly above no change (0.0546) and the population trend\footnote{Population trend is the mean change of all individuals.} (0.0557), note the measurement noise, visible as \tauprotein{} decreases in Fig.~\ref{fig:dataset_adni_truth} (Appendix~\ref{app:observed_change}), but the lowest in NACC (0.0602 vs 0.0641 and 0.0621). \amyloid{} was the lowest in ADNI (0.0458 vs 0.0487 and 0.0478), and volume better than no change and equal to the population trend (0.0481 vs 0.0491 and 0.0481). Patient-specific rates or graphs conditioned on baseline clinical features, imaging embeddings (BrainIAC or MedSigLIP), or plasma biomarkers (pTau217, A$\beta$42/40, NfL and GFAP) showed differences of less than 1\% compared with PET-ODE model (TOST, Holm $p<0.001$). The only detectable improvement was a $0.18\%$ reduction in \tauprotein{} forecasting error among participants with baseline plasma measurements (sign-flip Holm $p<0.001$), although this was not statistically significant in the fold-level corrected analysis ($p=0.12$). Training without the survival coupling changed \tauprotein{} error by at most $0.07\%$ (ADNI $-0.07\%$, NB $p = 0.022$; reversed, n.s., in NACC), and random patient-level rates were inactive (learned SD $\approx 0.04$; full variant table in Appendix~C).

\begin{figure}[ht]
    \centering
    \input{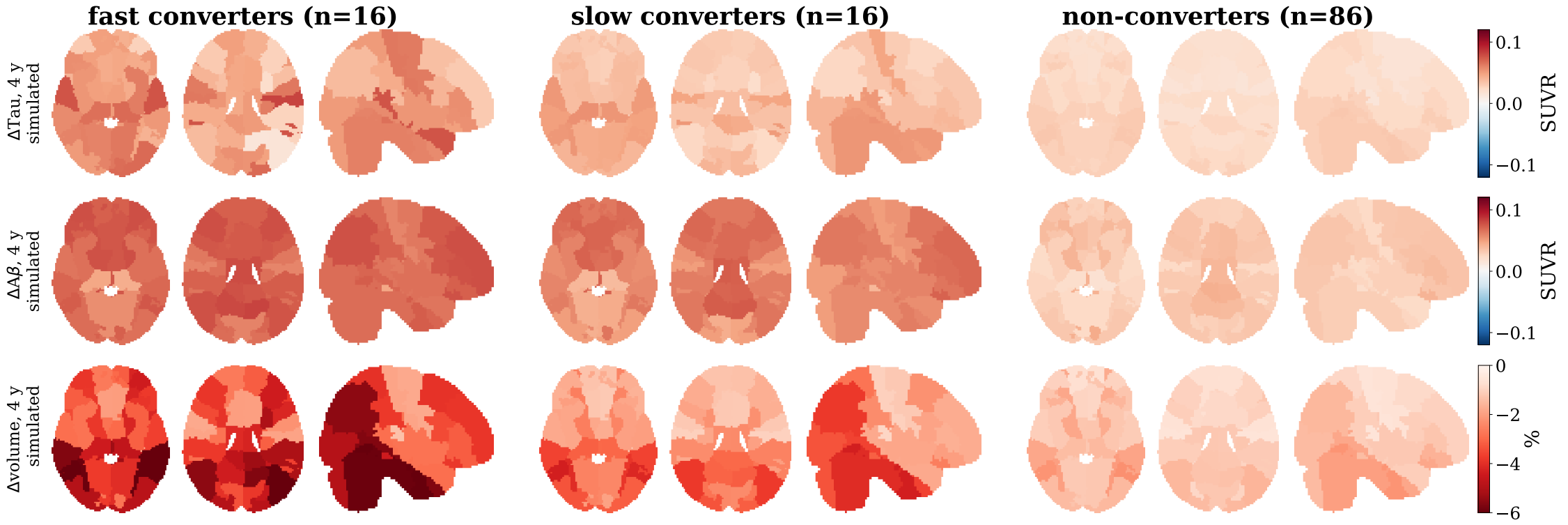}
    \caption{Simulated 4-year change in \tauprotein{}, \amyloid{} and volume by progression group (ADNI, landmark CDR 0.5; out-of-fold models).}
    \label{fig:slow_vs_fast}
\end{figure}

\begin{figure}[ht]
    \centering
    \input{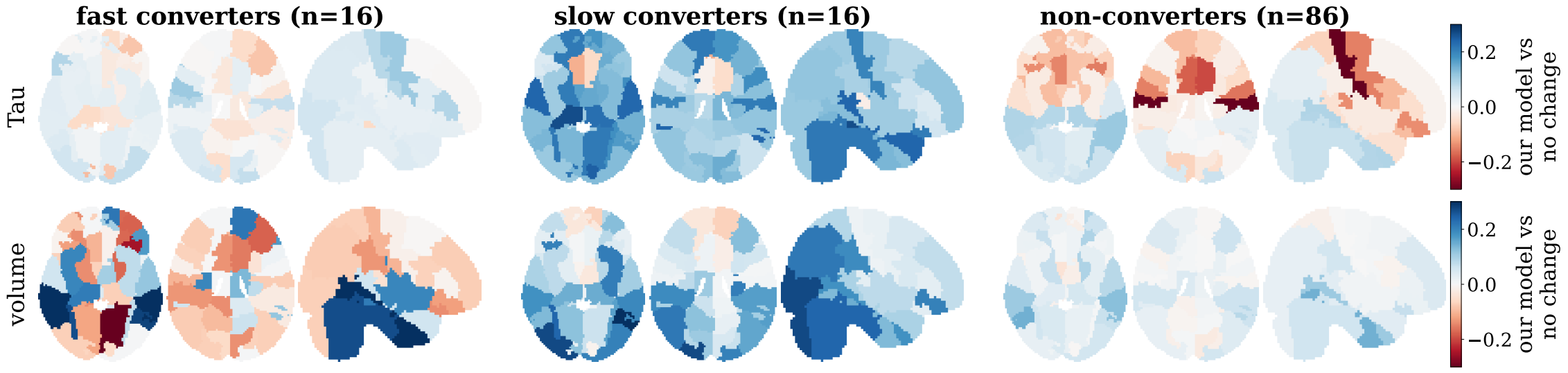}
    \caption{Regional forecast skill $1 - \text{MAE}_{\text{model}}/\text{MAE}_{\text{no change}}$ by progression group.}
    \label{fig:tau_volume_profiles}
\end{figure}

\noindent\textbf{Progression profiles.} Grouping landmark-CDR-0.5 participants by outcome (dementia within / after 2 years, dementia-free $\geq 3$ years; 16 / 16 / 86 with follow-up imaging), the simulated 4-year \tauprotein{} increase and volume loss ordered as fast $>$ slow $>$ non-converters ($\Delta$\tauprotein{} 0.050 / 0.038 / 0.024; volume $-3.9$ / $-2.4$ / $-1.3\%$), matching their landmark \tauprotein{} (0.46 / 0.25 / 0.10 SUVR above reference; Figure~\ref{fig:slow_vs_fast}). Forecast skill vs no change (Figure~\ref{fig:tau_volume_profiles}) was highest in slow converters (median 0.12 \tauprotein{} / 0.06 volume; 63 and 59 of 68 regions better), near zero in fast converters (0.015 / $-0.014$) and $-0.021$ / 0.014 in non-converters.

\begin{figure}[ht]
    \centering
    \input{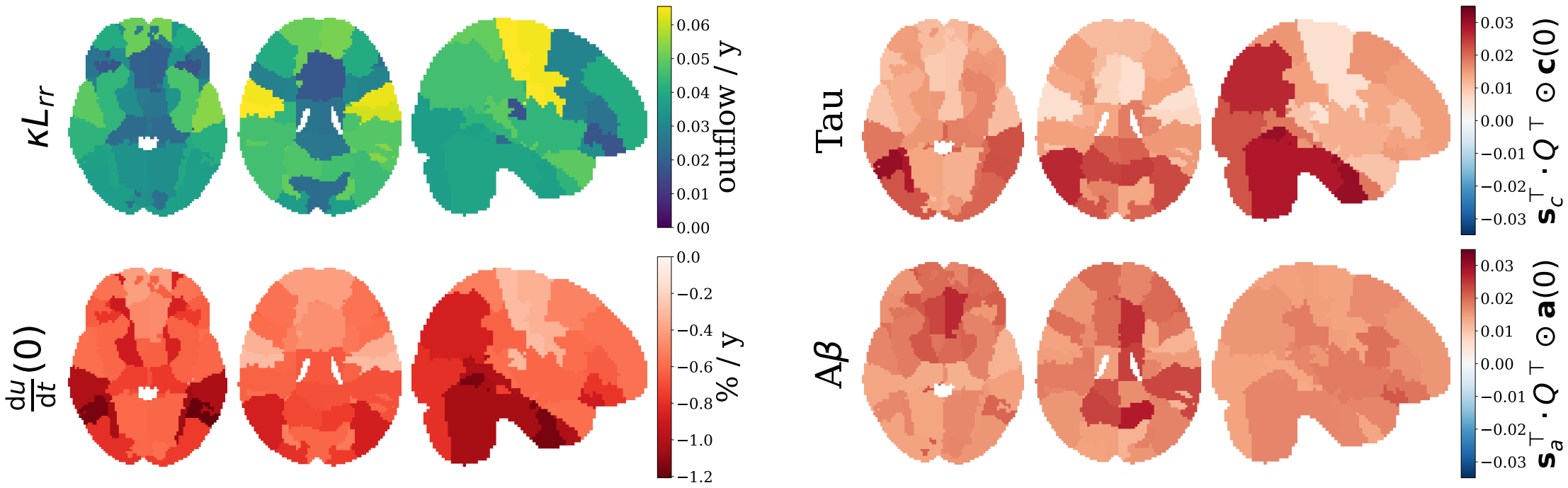}
    \caption{Left: landmark \tauprotein{} outflow $\kappa d_r$ and volume loss rate. Right: \tauprotein{} and \amyloid{} contributions $(\mathbf{s}_m^\top Q^\top) \odot \mathbf{x}_m(0)$ to the log-hazard (NACC, CDR 0.5).}
    \label{fig:explainability_initializations}
\end{figure}

\noindent\textbf{Hazard maps and regional dynamics.} The weight maps $\mathbf{s}_m^\top \cdot Q^\top$ (Appendix~\ref{app:weight_maps}, Figure~\ref{fig:explainability_graph}) were positive almost everywhere for \tauprotein{} and \amyloid{} (maximum 0.015 per unit of $x_m/\sigma_m$; coefficient of variation 0.16 and 0.13) and near zero for atrophy ($|\cdot| < 0.004$). The contribution maps (Figure~\ref{fig:explainability_initializations}, right) were stable across the 25 CV models (median Spearman 0.87 \tauprotein{}, 0.66 \amyloid{}), largest in the Left/Right (L/R) entorhinal, R inferior temporal, L banks of the superior temporal sulcus (STS) and R fusiform for \tauprotein{}, and the R banks of the STS, L precuneus, L rostral/caudal anterior and L posterior cingulate for \amyloid{}. Diffusion outflow $\kappa d_r$ spanned 0.011--0.066 per year, and the landmark volume loss rate 0.3--1.2\% per year, largest in the medial and inferior temporal regions (Figure~\ref{fig:explainability_initializations}, left).

\section{Discussion}\label{section:discussion}

\noindent\textbf{Forecast errors track disease stage.} The model forecasts slow converters best, as in non-converters the true annual change is below the measurement noise, so any predicted increase adds error. Fast converters lose volume fastest and most heterogeneously, which population rates under-represent. The observed regional \tauprotein{} decreases cannot come from the growth term (only diffusion redistributes \tauprotein{}) and reflect test--retest variability (3--5\% of SUVR), partial-volume loss as the cortex atrophies, and short follow-up intervals.

\noindent\textbf{The initial state differentiates the profiles.} The simulated 4-year changes ordered the groups exactly as their landmark \tauprotein{}, Cox on the simulated state matched Cox on the landmark PET, and conditioning the rates or the graph on clinical features, image embeddings or plasma did not materially improve predictive performance. With shared dynamics the trajectory is a function of the landmark state, so the profiles differ in where participants start, not in how fast they progress.

\noindent\textbf{Does the DK-68 graph diffuse the biomarkers correctly?} Against 100 degree-preserving random graphs (adjacency randomised; degrees and edge weights kept), the anatomical graph had the lowest \tauprotein{} forecast error of all 100 in ADNI (rank $p = 0.010$) but only by $0.16\%$, was below the null median in NACC ($-0.08\%$, $p = 0.069$), and made no difference to time to dementia or held-out likelihood. Removing diffusion increased \tauprotein{} error by $0.4\%$, and learned patient-specific graphs were equivalent within $1\%$. The network term thus contributes little beyond local growth over this horizon, consistent with the spatial pattern of past spread already being encoded in the landmark scan.

\noindent\textbf{Which regions drive the risk of dementia?} With near-uniform, fold-unstable weights, the model links risk to the overall \tauprotein{} and \amyloid{} burden rather than to specific regions. The stable contribution maps sit where that burden is, entorhinal, fusiform, inferior temporal and banks of the STS for \tauprotein{} (Braak I--IV and adjacent regions \cite{caon2026high}), banks of the STS, precuneus and cingulate for \amyloid{} \cite{palmqvist2017earliest}. The two proteins contributed similarly on average ($1.04$ and $1.18$), but \tauprotein{} carried $64\%$ of the between-participant variance, consistent with \tauprotein{} PET outperforming \amyloid{} PET as a prognostic marker \cite{ossenkoppele2021accuracy}.

\noindent\textbf{What does coupling simulation and survival buy?} Neither direction improves accuracy, the PET-ODE matched regional Cox, and trajectory-only training forecast all three modalities equally well (Section~6), so the coupling is essentially free in both directions, and what it buys is a mechanistic, interpretable read-out of risk with regional trajectories, hazard maps and per region contributions, at no cost in discrimination or calibration.

\section*{Future directions}

Progression in AD is very complex and there is high variability across patients. We believe each patient should be modelled with their independent hazard function, which does not agree with the Cox proportional hazards assumption. Additionally, this heterogeneity should also be resembled in the biological markers. The biggest bottleneck for this task is the lack of data, which needs to provide patients that are tracked for a long time window. Applying this framework in larger cohorts would validate our hypotheses. One can also apply this to study resilience, meaning this could be used to predict who, despite pathology, will remain healthy and what are the brain signatures behind this.

\midlacknowledgments{\scriptsize{DC is supported by EU's HE MSCA COFUND Programme grant agreement No.101081355-SMASH and by the Republic of Slovenia. Views and opinions expressed are however those of the author(s) only and do not necessarily reflect those of the EU or ERA. Neither the EU nor the granting authority can be held responsible for them.

Data used in the preparation of this article were obtained from the Alzheimer's Disease Neuroimaging Initiative (ADNI) database (adni.loni.usc.edu). The ADNI was launched in 2003 as a public-private partnership, led by Principal Investigator Michael W. Weiner, MD. The primary goal of ADNI has been to test whether serial magnetic resonance imaging (MRI), positron emission tomography (PET), other biological markers, and clinical and neuropsychological assessment can be combined to measure the progression of mild cognitive impairment (MCI) and early Alzheimer's disease (AD). For up-to-date information, see www.adni-info.org.

Data collection and sharing for the Alzheimer's Disease Neuroimaging Initiative (ADNI) is funded by the National Institute on Aging (National Institutes of Health Grant U19 AG024904). The grantee organization is the Northern California Institute for Research and Education. In the past, ADNI has also received funding from the National Institute of Biomedical Imaging and Bioengineering, the Canadian Institutes of Health Research, and private sector contributions through the Foundation for the National Institutes of Health (FNIH) including generous contributions from the following: AbbVie, Alzheimer's Association; Alzheimer's Drug Discovery Foundation; Araclon Biotech; BioClinica, Inc.; Biogen; Bristol-Myers Squibb Company; CereSpir, Inc.; Cogstate; Eisai Inc.; Elan Pharmaceuticals, Inc.; Eli Lilly and Company; EuroImmun; F. Hoffmann-La Roche Ltd and its affiliated company Genentech, Inc.; Fujirebio; GE Healthcare; IXICO Ltd.; Janssen Alzheimer Immunotherapy Research \& Development, LLC.; Johnson \& Johnson Pharmaceutical Research \& Development LLC.; Lumosity; Lundbeck; Merck \& Co., Inc.; Meso Scale Diagnostics, LLC.; NeuroRx Research; Neurotrack Technologies; Novartis Pharmaceuticals Corporation; Pfizer Inc.; Piramal Imaging; Servier; Takeda Pharmaceutical Company; and Transition Therapeutics.

The NACC database is funded by NIA/NIH Grant U24 AG072122. NACC data are contributed by the NIA-funded ADRCs: P30 AG062429 (PI James Brewer, MD, PhD), P30 AG066468 (PI Oscar Lopez, MD), P30 AG062421 (PI Teresa Gomez-Isla, MD), P30 AG066509 (PI Thomas Grabowski, MD), P30 AG066514 (PI Mary Sano, PhD), P30 AG066530 (PI Helena Chui, MD, Arthur Toga, PhD), P30 AG066507 (PI Marilyn Albert, PhD), P30 AG066444 (PI David Holtzman, MD), P30 AG066518 (PIs Lisa Silbert, MD, Kevin Duff, PhD), P30 AG066512 (PI Thomas Wisniewski, MD), P30 AG066462 (PI Scott Small, MD), P30 AG072979 (PI David Wolk, MD), P30 AG072972 (PIs Charles DeCarli, MD, Rachel Whitmer, PhD), P30 AG072976 (PI Andrew Saykin, PsyD), P30 AG072975 (PI Julie Schneider, MD, MS), P30 AG072978 (PI Ann McKee, MD), P30 AG072977 (PI Robert Vassar, PhD), P30 AG066519 (PI Joshua Grill, PhD), P30 AG062677 (PIs Brad Boeve, MD, Ronald Petersen, MD, PhD), P30 AG079280 (PI Jessica Langbaum, PhD), P30 AG062422 (PI Gil Rabinovici, MD), P30 AG066511 (PI Allan Levey, MD, PhD), P30 AG072946 (PI Linda Van Eldik, PhD), P30 AG062715 (PI Sanjay Asthana, MD, FRCP), P30 AG072973 (PI Russell Swerdlow, MD), P30 AG066506 (PIs Glenn Smith, PhD, ABPP, David Lowenstein, PhD, Ranjan Duara, MD), P30 AG066508 (PIs Stephen Strittmatter, MD, PhD, Christopher Van Dyck, MD), P30 AG066515 (PI Victor Henderson, MD, MS), P30 AG072947 (PI Suzanne Craft, PhD), P30 AG072931 (PI Henry Paulson, MD, PhD), P30 AG066546 (PIs Sudha Seshadri, MD, Gladys Maestre, MD, PhD), P30 AG086401 (PI Erik Roberson, MD, PhD), P30 AG086404 (PI Gary Rosenberg, MD), P30 AG086403 (PI Angela Jefferson, PhD), P30 AG072958 (PIs Heather Whitson, MD, Gwenn Garden, MD, PhD), P30 AG072959 (PI Jagan Pillai, MD, PhD), P30 AG092752 (Ihab Hajjar, MD, MS).

The NACC database is funded by NIA/NIH Grant U24 AG072122. SCAN is a multi-institutional project that was funded as a U24 grant (AG067418) by the National Institute on Aging in May 2020. Data collected by SCAN and shared by NACC are contributed by the NIA-funded ADRCs as follows: Arizona Alzheimer's Center - P30 AG072980 (PI: Eric Reiman, MD); R01 AG069453 (PI: Eric Reiman (contact), MD); P30 AG019610 (PI: Eric Reiman, MD); and the State of Arizona which provided additional funding supporting our center; Boston University - P30 AG013846 (PI Neil Kowall MD); Cleveland ADRC - P30 AG062428 (James Leverenz, MD); Cleveland Clinic, Las Vegas -- P20AG068053; Columbia - P50 AG008702 (PI Scott Small MD); Duke/UNC ADRC -- P30 AG072958; Emory University - P30AG066511 (PI Levey Allan, MD, PhD); Indiana University - R01 AG19771 (PI Andrew Saykin, PsyD); P30 AG10133 (PI Andrew Saykin, PsyD); P30 AG072976 (PI Andrew Saykin, PsyD); R01 AG061788 (PI Shannon Risacher, PhD); R01 AG053993 (PI Yu-Chien Wu, MD, PhD); U01 AG057195 (PI Liana Apostolova, MD); U19 AG063911 (PI Bradley Boeve, MD); and the Indiana University Department of Radiology and Imaging Sciences; Johns Hopkins - P30 AG066507 (PI Marilyn Albert, Phd.); Mayo Clinic - P50 AG016574 (PI Ronald Petersen MD PhD); Mount Sinai - P30 AG066514 (PI Mary Sano, PhD); R01 AG054110 (PI Trey Hedden, PhD); R01 AG053509 (PI Trey Hedden, PhD); New York University - P30AG066512-01S2 (PI Thomas Wisniewski, MD); R01AG056031 (PI Ricardo Osorio, MD); R01AG056531 (PIs Ricardo Osorio, MD; Girardin Jean-Louis, PhD); Northwestern University - P30 AG013854 (PI Robert Vassar PhD); R01 AG045571 (PI Emily Rogalski, PhD); R56 AG045571, (PI Emily Rogalski, PhD); R01 AG067781, (PI Emily Rogalski, PhD); U19 AG073153, (PI Emily Rogalski, PhD); R01 DC008552, (M.-Marsel Mesulam, MD); R01 AG077444, (PIs M.-Marsel Mesulam, MD, Emily Rogalski, PhD); R01 NS075075 (PI Emily Rogalski, PhD); R01 AG056258 (PI Emily Rogalski, PhD); Oregon Health and Science University - P30 AG066518 (PIs Lisa Silbert, MD, Kevin Duff, PhD); R56 AG074321 (PI Jeffrey Kaye, MD); Rush University - P30 AG010161 (PI David Bennett MD); Stanford -- P30AG066515; P50 AG047366 (PI Victor Henderson MD MS); University of Alabama, Birmingham -- P20; University of California, Davis - P30 AG10129 (PI Charles DeCarli, MD); P30 AG072972 (PI Charles DeCarli, MD); University of California, Irvine - P50 AG016573 (PI Frank LaFerla PhD); University of California, San Diego - P30AG062429 (PI James Brewer, MD, PhD); University of California, San Francisco - P30 AG062422 (Rabinovici, Gil D., MD); University of Kansas - P30 AG035982 (Russell Swerdlow, MD); University of Kentucky - P30 AG028283-15S1 (PIs Linda Van Eldik, PhD and Brian Gold, PhD); University of Michigan ADRC - P30AG053760 (PI Henry Paulson, MD, PhD) P30AG072931 (PI Henry Paulson, MD, PhD) Cure Alzheimer's Fund 200775 - (PI Henry Paulson, MD, PhD) U19 NS120384 (PI Charles DeCarli, MD, University of Michigan Site PI Henry Paulson, MD, PhD) R01 AG068338 (MPI Bruno Giordani, PhD, Carol Persad, PhD, Yi Murphey, PhD) S10OD026738-01 (PI Douglas Noll, PhD) R01 AG058724 (PI Benjamin Hampstead, PhD) R35 AG072262 (PI Benjamin Hampstead, PhD) W81XWH2110743 (PI Benjamin Hampstead, PhD) R01 AG073235 (PI Nancy Chiaravalloti, University of Michigan Site PI Benjamin Hampstead, PhD) 1I01RX001534 (PI Benjamin Hampstead, PhD) IRX001381 (PI Benjamin Hampstead, PhD); University of New Mexico - P20 AG068077 (Gary Rosenberg, MD); University of Pennsylvania - State of PA project 2019NF4100087335 (PI David Wolk, MD); Rooney Family Research Fund (PI David Wolk, MD); R01 AG055005 (PI David Wolk, MD); University of Pittsburgh - P50 AG005133 (PI Oscar Lopez MD); University of Southern California - P50 AG005142 (PI Helena Chui MD); University of Washington - P50 AG005136 (PI Thomas Grabowski MD); University of Wisconsin - P50 AG033514 (PI Sanjay Asthana MD FRCP); Vanderbilt University -- P20 AG068082; Wake Forest - P30AG072947 (PI Suzanne Craft, PhD); Washington University, St. Louis - P01 AG03991 (PI John Morris MD); P01 AG026276 (PI John Morris MD); P20 MH071616 (PI Dan Marcus); P30 AG066444 (PI John Morris MD); P30 NS098577 (PI Dan Marcus); R01 AG021910 (PI Randy Buckner); R01 AG043434 (PI Catherine Roe); R01 EB009352 (PI Dan Marcus); UL1 TR000448 (PI Brad Evanoff); U24 RR021382 (PI Bruce Rosen); Avid Radiopharmaceuticals / Eli Lilly; Yale - P50 AG047270 (PI Stephen Strittmatter MD PhD); R01AG052560 (MPI: Christopher van Dyck, MD; Richard Carson, PhD); R01AG062276 (PI: Christopher van Dyck, MD); 1Florida - P30AG066506-03 (PI Glenn Smith, PhD); P50 AG047266 (PI Todd Golde MD PhD).

This research was supported by the ADRC Consortium for Clarity in ADRD Research Through Imaging (CLARiTI) with funding from the National Institute on Aging (NIA) U01AG082350. The NACC database is funded by NIA/NIH Grant U24 AG072122. SCAN is a multi-institutional project that was funded as a U24 grant (AG067418) by the National Institute on Aging in May 2020. CLARiTI data are contributed by the NIA-funded ADRCs listed under NACC Data Acknowledgement at the following link: https://www.naccdata.org/publish-with-nacc-data/.}\normalsize}

\bibliography{bibliography}

\clearpage
\newpage
\appendix

\section{Transfer learned dynamics from ADNI to NACC}

\begin{table}[ht]
    \centering
    \begin{tabular}{p{6.4cm} | p{2.3cm} | p{2.3cm} | p{2.3cm} }
        \hline
        \hline
         & \hfil C-Index (CDR 0.5) & \hfil IBS (CDR 0.5) & \hfil C-Index (all)\\
         \hline
         \hfil Cox-PET$_{\text{sc}}$ & \hfil 0.658 $\pm$ 0.005 & \hfil 0.100 $\pm$ 0.001 & \hfil 0.736 $\pm$ 0.005 \\
         \hfil Cox-PET$_{\text{reg}}$ & \hfil 0.662 $\pm$ 0.020 & \hfil 0.109 $\pm$ 0.006 & \hfil 0.751 $\pm$ 0.029 \\
         \hfil Cox-PET$_{\text{reg}}$+features & \hfil 0.666 $\pm$ 0.007 & \hfil 0.109 $\pm$ 0.004 & \hfil 0.760 $\pm$ 0.007 \\
         \hline
         \hfil ODE, ADNI hazard & \hfil 0.665 $\pm$ 0.011 & \hfil 0.101 $\pm$ 0.000 & \hfil 0.759 $\pm$ 0.010 \\
         \hfil ODE, NACC hazard & \hfil 0.659 $\pm$ 0.010 & \hfil 0.110 $\pm$ 0.001 & \hfil 0.754 $\pm$ 0.010 \\
         \hline
         \hfil ODE+features, ADNI hazard & \hfil 0.664 $\pm$ 0.010 & \hfil 0.101 $\pm$ 0.000 & \hfil 0.759 $\pm$ 0.009 \\
         \hfil ODE+features, NACC hazard & \hfil 0.661 $\pm$ 0.010 & \hfil 0.109 $\pm$ 0.001 & \hfil 0.754 $\pm$ 0.010 \\
         \hfil ODE+features+CDR, ADNI hazard & \hfil 0.665 $\pm$ 0.010 & \hfil 0.100 $\pm$ 0.000 & \hfil 0.759 $\pm$ 0.009 \\
         \hfil ODE+features+CDR, NACC hazard & \hfil 0.660 $\pm$ 0.010 & \hfil 0.109 $\pm$ 0.001 & \hfil 0.754 $\pm$ 0.010 \\
         \hline
         \hline
    \end{tabular}
    \caption{Time to dementia (CDR $\geq$ 1) from the landmark \tauprotein{} PET in NACC (721 participants; landmark CDR 0.5:
    309, 36 events), internal 5-fold cross-validation repeated over 5 seeds (mean $\pm$ SD over seeds). The ODE dynamics
    (population parameters and, for the ``+features'' rows, the feature-to-rate layer) were trained on ADNI and kept fixed;
    NACC trajectories were simulated from each participant's landmark state with these equations. The hazard was either
    taken from the ADNI fit (``ADNI hazard'') or re-learned on the NACC training folds (``NACC hazard''). Cox models were
    fitted on the NACC training folds. Features exclude CDR unless stated. Cox-CDR uses the landmark CDR global and box
    scores, age and sex.}
    \label{tab:nacc_cv}
\end{table}

To test whether the mechanistic dynamics learned in ADNI generalise, we froze the ADNI-trained ODE (population parameters and feature-to-rate layer), simulated regional \tauprotein{}, amyloid and volume trajectories for every NACC participant from their landmark PET, and evaluated the resulting hazard in NACC by 5-fold cross-validation, either keeping the ADNI hazard or re-learning it on NACC. This means that we learned the forecasting on ADNI without learning the hazard of time to Dementia, leaving that to be fit in NACC. Discrimination was on par with Cox models fitted directly on NACC (Table~\ref{tab:nacc_cv}), and the ADNI hazard was better calibrated than the re-learned one (IBS 0.101 vs 0.110), indicating that the dynamics and the risk read-out transfer across cohorts without refitting.

\section{Observed regional change by progression group}\label{app:observed_change}

\begin{figure}[ht]
    \centering
    \input{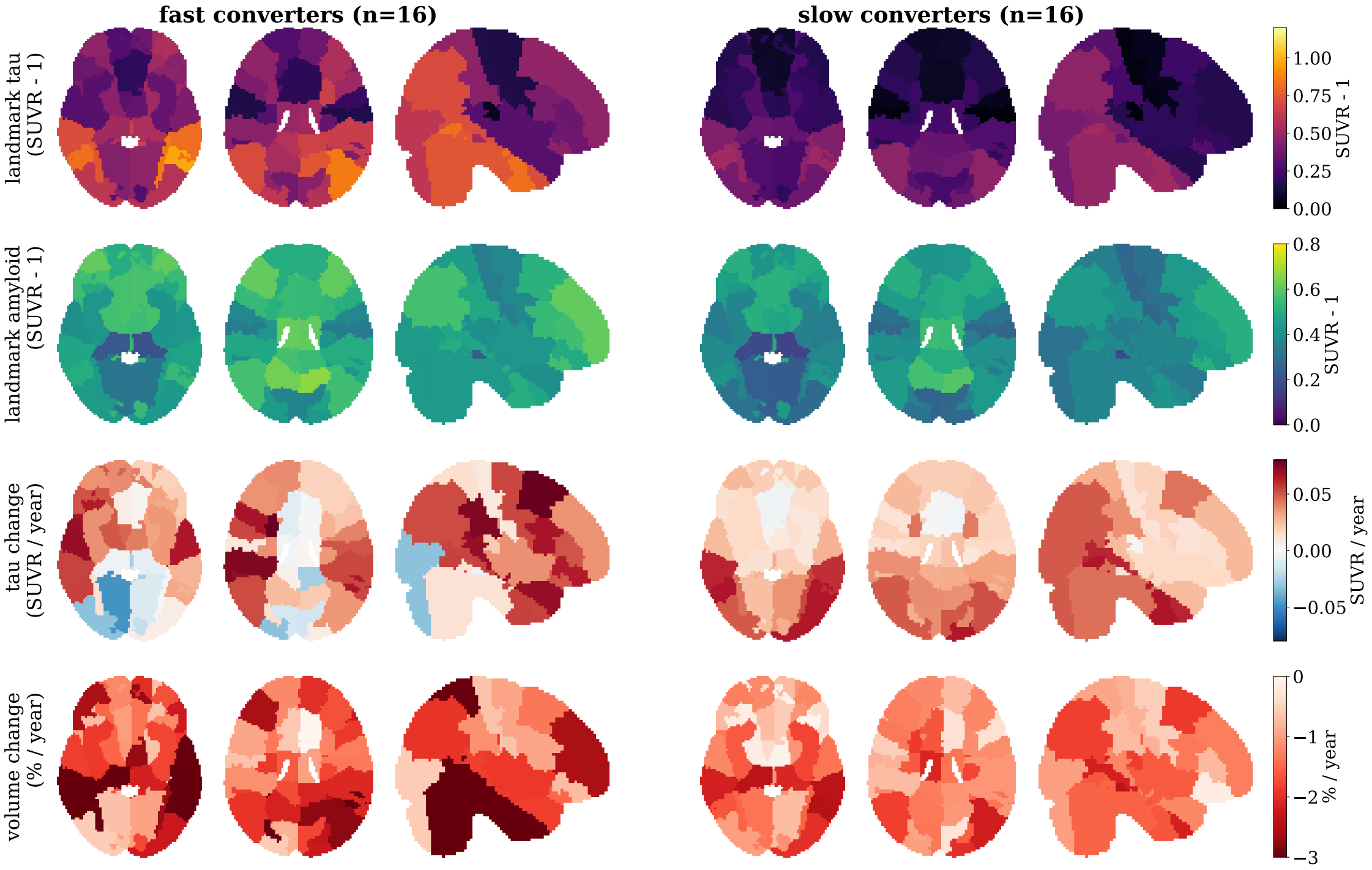}
    \caption{Observed annual change per region of fast and slow progressors (ADNI, landmark CDR 0.5).}
    \label{fig:dataset_adni_truth}
\end{figure}

Observed annual change per region between the landmark and the last follow-up scan (\tauprotein{}: SUVR per year; volume: \% per year), for fast and slow converters with follow-up imaging (16 each; groups defined by the outcome as in Section~6). Negative \tauprotein{} changes illustrate the measurement noise discussed in the main text: the growth term of the model cannot decrease \tauprotein{}, so these reflect test--retest variability, partial-volume effects and short scan intervals rather than true clearance.

\section{Hazard weight maps}\label{app:weight_maps}

\begin{figure}[ht]
    \centering
    \input{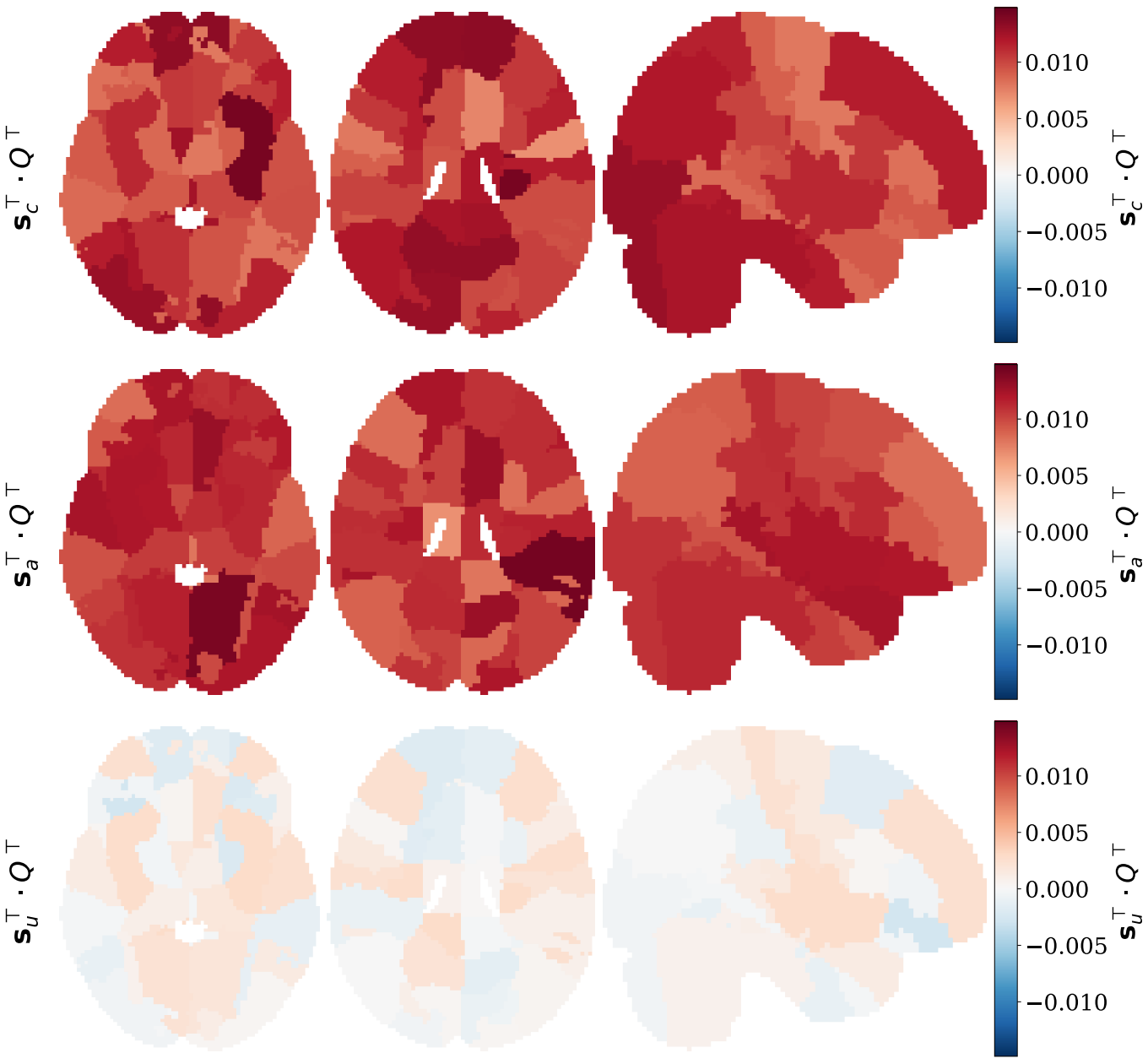}
    \caption{Hazard maps $\mathbf{s}_m^\top \cdot Q^\top$: regional weight of \tauprotein{}, \amyloid{} and atrophy in the log-hazard (one colour scale).}
    \label{fig:explainability_graph}
\end{figure}

Learned weight maps $\mathbf{s}_m^\top \cdot Q^\top$ of the PET-ODE (all-ADNI fit). As reported in the Results, the \tauprotein{} and \amyloid{} weights are positive in almost every region and near-uniform (coefficient of variation 0.16 and 0.13), their regional ordering is not reproducible across the 25 cross-validation models, and the atrophy weights are close to zero; the hazard therefore reads the overall \tauprotein{} and \amyloid{} burden, and the stable regional structure lies in the contribution maps of the main text.

\section{Our model versus population trend per region}

\begin{figure}[ht]
    \centering
    \includegraphics[width=\textwidth]{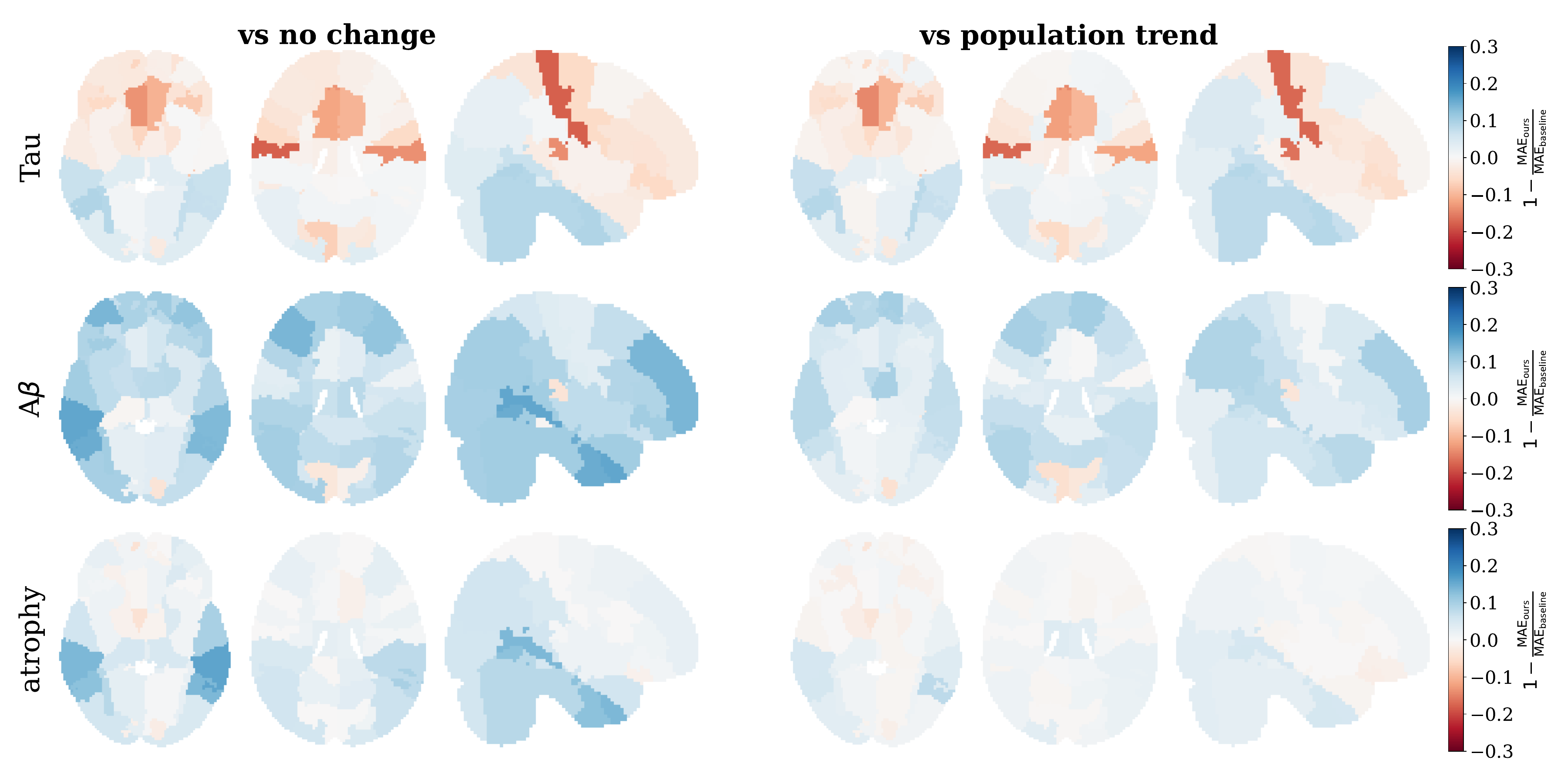}
    \caption{Per region performance comparison against no change and population mean rate.}
    \label{fig:vs_pop}
\end{figure}

\end{document}